\documentclass[lettersize,journal]{IEEEtran}
\usepackage{amsmath,amsfonts}
\usepackage{array}
\usepackage{textcomp}
\usepackage{stfloats}
\usepackage{framed}
\usepackage{url}
\usepackage{verbatim}
\usepackage{graphicx}
\usepackage{cite}
\usepackage{booktabs}
\usepackage{adjustbox}
\usepackage{comment}
\usepackage{hhline}
\usepackage{multirow}
\usepackage{colortbl}
\usepackage{amssymb}
\usepackage{xcolor}
\usepackage{algorithm}
\usepackage{algpseudocode}
\newlength{\sddwidth}
\algrenewcommand{\algorithmicrequire}{\textbf{Input:}}
\algrenewcommand{\algorithmicensure}{\textbf{Output:}}
\newcommand{\spc}{\hspace{1pt}}
\usepackage{pifont}
\newcommand{\cmark}{\ding{51}}
\newcommand{\xmark}{\textcolor{gray!60}{\ding{55}}}
\newcommand{\cnum}[1]{\textcircled{\raisebox{-0.3pt}{\scriptsize #1}}}
\definecolor{lightgray}{HTML}{E4EBF8}
\usepackage[
    colorlinks=true,
    linkcolor=blue, 
    citecolor=green,  
    urlcolor=blue  ]{hyperref}

\begin{document}

\newcommand{\model}{ACUC-FM}

\title{ACUC-FM: Anchored Contextual Utility-Calibrated Flow \\ Matching for Multi-Agent Interactive Trajectory Prediction}

\author{Yanping Wu, Edmond S. L Ho, Dezong Zhao, David Flynn,
        Chongfeng Wei\IEEEauthorrefmark{1}%
\thanks{\IEEEauthorrefmark{1}Chongfeng Wei is the corresponding author.}
\thanks{Yanping Wu, Dezong Zhao, David Flynn, and Chongfeng Wei are with the James Watt School of Engineering, University of Glasgow, Glasgow, G12 8QQ, United Kingdom (e-mail: 3066431W@student.gla.ac.uk; \{Dezong.Zhao, David.Flynn, Chongfeng.Wei\}@glasgow.ac.uk).}
\thanks{Edmond S. L Ho is with the School of Computing Science, University of Glasgow, Glasgow, G12 8QQ, United Kingdom (e-mail: Shu-Lim.Ho@glasgow.ac.uk).}}



\maketitle
\begin{abstract}
Human--robot interaction and collective behavior understanding draw on multi-agent trajectory prediction in applications such as robot navigation among pedestrians and sports motion analysis.
To capture uncertainty in motion prediction, flow matching offers a generative framework for modeling multiple plausible trajectories conditioned on interaction context.
However, a key limitation remains: existing models mainly minimize the overall prediction error without explicitly assessing whether neighboring-agent context reduces or increases the task error, leaving beneficial and harmful contextual effects neither distinguished nor constrained.
To address this limitation, we propose \model, an anchored contextual utility calibration framework for context-conditioned flow matching in multi-agent trajectory prediction.
Keeping the base condition fixed, \model\ constructs paired factual and counterfactual predictions at matched flow states and times to characterize context-induced responses in the velocity field.
An exponential moving average anchor compares its task-level prediction errors with and without context across multiple prediction horizons to estimate contextual utility and distinguish beneficial, neutral, and harmful effects. 
Based on these estimates, we formulate a utility calibration objective to preserve beneficial gains and suppress harmful responses while imposing no additional calibration constraints on neutral effects. Calibration is applied only during training, without requiring additional utility estimation or calibration steps at inference.
Extensive experiments on three benchmarks demonstrate that \model\ achieves competitive performance without additional calibration overhead at inference.
\end{abstract}


\section{Introduction}
Human--robot interaction and multimedia scene understanding draw on multi-agent trajectory prediction to anticipate future motion across diverse interactive scenes~\cite{gupta2018social,salzmann2023robots,wang2021multi}. 
This task must account for both uncertainty in future motion and inter-agent dependencies: the same motion history may correspond to multiple plausible futures, which are further shaped by the positions, velocities, and motion tendencies of surrounding agents~\cite{alahi2016social,gupta2018social,yuan2021agentformer}. 
Such dependencies can involve both pairwise and group interactions and evolve over time~\cite{xu2022groupnet,yuan2021agentformer,wang2021multi}.
Therefore, multimodal trajectory prediction in multi-agent
environments must not only capture multiple plausible futures but also effectively use interaction context to keep predictions consistent with the current scene.

To this end, prior studies have modeled inter-agent dependencies through social pooling, relational graphs, and attention mechanisms, and used generative models to represent multiple plausible futures~\cite{alahi2016social,gupta2018social,xu2022groupnet,yuan2021agentformer}.
In this context, flow matching (FM) provides a context-conditioned generative framework based on continuous velocity fields~\cite{lipman2023flow,tong2024tmlr-improving,liu2022flow}.
For example, MoFlow~\cite{fu2025moflow} encodes motion history and inter-agent interactions, jointly models multiple plausible future motions, and masks noisy trajectory embeddings during training to encourage the model to exploit contextual information. TrajFlow~\cite{yan2025trajflow} injects context into the generative process via cross-attention and adopts self-conditioning during training to mitigate the model's over-reliance on noisy inputs.
These studies offer different approaches to conditional prediction using interaction context, but prediction performance alone does not reveal whether context-induced changes benefit the task.

\begin{figure}[t]
    \centering
    \includegraphics[width=\columnwidth]{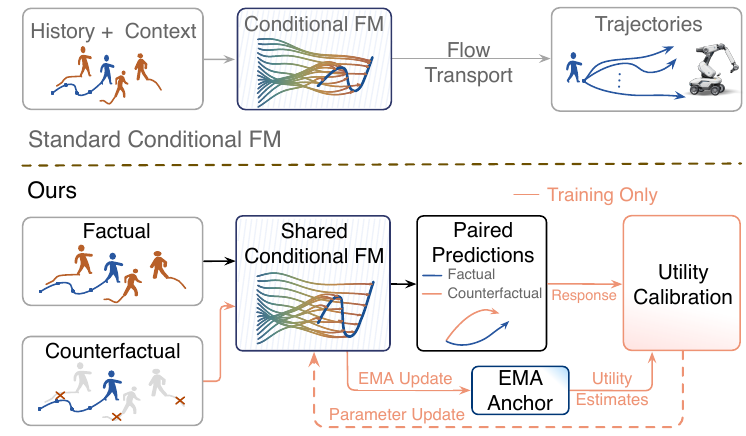}
\caption{Schematic comparison between standard context-conditioned FM and \model\ for multi-agent trajectory prediction. \textit{Top:} Standard context-conditioned FM generates trajectories conditioned on motion history and social context.
\textit{Bottom:} \model\ compares paired predictions with and without social context. An EMA anchor estimates utility from task-level errors, guiding calibration to preserve beneficial gains and suppress harmful responses. Comparison and calibration are confined to training. }
    \label{fig:introd}
\end{figure}

This gap highlights the distinction between conditional generation quality and the actual contribution of context. 
Indeed, context is not always beneficial. 
Previous trajectory prediction studies have identified redundant interactions as a potential source of interference and adopted sparse interaction modeling to reduce the influence of unnecessary information~\cite{shi2021sgcn,shi2023representing}. 
Other work has used counterfactual analysis to mitigate the adverse effects of environmental bias on prediction~\cite{chen2021human}. 
Causal invariance has also been explored to reduce reliance on spurious features and improve motion forecasting under distribution shifts~\cite{liu2022towards}.
These studies suggest that interaction context should be evaluated in terms of its actual impact on prediction.
However, the overall prediction error under a given context does not, by itself, reveal whether that context reduces or increases error relative to predictions without neighboring-agent context. 
The FM methods discussed above primarily optimize context-conditioned prediction performance, without explicitly supervising this error change or imposing differentiated constraints on beneficial and harmful contextual effects~\cite{fu2025moflow,yan2025trajflow}.
Therefore, we seek to complement conditional prediction with task-level utility estimation to quantify context-induced error changes and guide contextual responses. This motivates our research question:
\begin{framed}
 \textit{How can contextual utility be estimated in context-conditioned FM and used to preserve beneficial gains while suppressing harmful responses?}
\end{framed}

To address this question, we propose \model, an \underline{A}nchored \underline{C}ontextual \underline{U}tility \underline{C}alibration framework for multi-agent trajectory prediction with context-conditioned FM.
Fig.~\ref{fig:introd} contrasts standard context-conditioned FM (\textit{top}) with \model\ (\textit{bottom}), which augments context-conditioned trajectory generation with contextual response analysis and utility calibration.
\textbf{First}, we use the target's motion history as the base condition and the motion information of surrounding agents as context, retaining both in the factual branch and only the target's motion history in the counterfactual branch.
The factual and counterfactual branches share a predictor and produce paired predictions using identical flow states, flow times, and random realizations. 
Their prediction differences therefore characterize context-induced responses and the corresponding changes in the velocity field.
\textbf{Second}, inspired by exponential moving average (EMA) target networks~\cite{tarvainen2017mean,grill2020bootstrap}, we maintain a slowly evolving EMA anchor that compares its task-level prediction errors with and without context across multiple prediction horizons to estimate contextual utility.
\textbf{Third}, guided by these estimates, we design a utility calibration objective to preserve beneficial gains and suppress harmful responses.
For effects identified as harmful, suppression is active only when the current factual prediction remains less accurate than its counterfactual counterpart; neutral effects receive no additional calibration constraints.
The comparison and calibration in Fig.~\ref{fig:introd} guide parameter updates only during training; inference uses only the factual branch, without additional utility evaluation or calibration.

We summarize our contributions below:
\begin{itemize}
    \item We propose \model, an anchored contextual utility calibration framework for FM-based multi-agent trajectory prediction that characterizes contextual responses in the velocity field through index-aligned paired factual and counterfactual predictions, enabled by candidate-specific query conditioning.
    \item We combine EMA-based utility estimation with a signed objective across prediction horizons to preserve beneficial gains and suppress harmful responses. 
   \item Experiments on ETH/UCY, NBA, and SDD demonstrate that \model\ achieves competitive performance against state-of-the-art baselines.
\end{itemize}

\section{Related Work}
\textbf{Trajectory Prediction}.
Early mainstream models typically use recurrent networks to encode motion dynamics: Social-LSTM~\cite{alahi2016social} shares hidden states among nearby pedestrians via social pooling, and 
Social-GAN~\cite{gupta2018social} combines adversarial learning with a variety loss to generate diverse plausible futures.
Graph-based models such as STGCNN~\cite{mohamed2020social} and GroupNet~\cite{xu2022groupnet} capture pairwise and group interactions, while STAR~\cite{yu2020spatio} and AgentFormer~\cite{yuan2021agentformer} employ attention mechanisms to model spatial and temporal dependencies.
Complementary approaches address future uncertainty: Trajectron++~\cite{salzmann2020trajectron++} integrates agent dynamics into multimodal forecasting, while PECNet~\cite{mangalam2020not} conditions trajectory generation on predicted endpoints.
Counterfactual analysis has also been used to mitigate environmental bias in trajectory prediction~\cite{chen2021human}.
Our work estimates the task-level utility of social context through paired predictions under matched flow states and uses these estimates to guide training-time calibration.

\textbf{Flow Matching for Trajectory Prediction}.
FM learns velocity fields that transport a source distribution to the data distribution through simulation-free training~\cite{lipman2023flow,tong2024tmlr-improving}; its probability-path design can facilitate sampling with fewer integration steps~\cite{lipman2023flow,liu2022flow}.
Zhang et al.~\cite{zhang2024spatio} condition spatio-temporal FM on target and neighboring agents' motion histories.
TrajFlow~\cite{yan2025trajflow} uses self-conditioning and confidence ranking, while MoFlow~\cite{fu2025moflow} combines joint candidate generation, best-candidate regression and classification, and distillation for one-step generation.
These methods optimize context-conditioned prediction, but their training objectives do not explicitly supervise the change in task-level error induced by incorporating context.
Our framework adds utility-based calibration to preserve beneficial gains and suppress harmful responses across prediction horizons.

\textbf{EMA-Based Models}.
EMA teachers provide consistency targets or pseudo-label supervision in semi-supervised learning~\cite{tarvainen2017mean,ma2025dual}, while momentum networks support contrastive learning~\cite{he2020momentum}, cross-view prediction and distillation~\cite{grill2020bootstrap,caron2021emerging}, and masked representation learning~\cite{baevski2022data2vec}. The original consistency distillation formulation also uses an EMA target network to align outputs at adjacent points along a probability flow ODE trajectory~\cite{song2023consistency}.
Our EMA anchor estimates task-level contextual utility to guide prediction calibration.

\section{Preliminaries}
\subsection{Conditional Flow Matching}
Let $\boldsymbol{y}\in\mathbb{R}^{T_\texttt{pred}\times 2}$ denote a future trajectory over $T_\texttt{pred}$ time steps, $\boldsymbol{C}$ the conditioning information, and $\tau\in[0,1]$ the flow time. 
Conditioned on $\boldsymbol C$, FM~\cite{lipman2023flow} learns a time-dependent velocity field that transports a source distribution $\mathcal P_0$ toward the conditional data distribution $\mathcal P_1(\cdot\mid\boldsymbol C)$:
\begin{equation}
    \frac{\mathrm d\boldsymbol z_\tau}{\mathrm d\tau}
    =
    \boldsymbol v_\theta
    (\boldsymbol z_\tau,\tau,\boldsymbol C),
    \qquad
    \boldsymbol z_0\sim\mathcal P_0,
    \label{eq:prelim_flow}
\end{equation}
where $\boldsymbol z_\tau$ denotes the intermediate flow state,
$\boldsymbol v_\theta$ is the time-dependent velocity field conditioned on $\boldsymbol C$,
and $\theta$ denotes the learnable model parameters.

Conditional flow matching (CFM) enables simulation-free training by regressing onto tractable sample-wise velocity targets, avoiding explicit evaluation of the generally intractable marginal target field. We adopt a standard Gaussian source in the vectorized trajectory space and draw $\boldsymbol\epsilon\sim\mathcal P_0$
independently of $(\boldsymbol y,\boldsymbol C)$. The linear interpolation
\begin{equation}
    \boldsymbol z_\tau  = (1-\tau)\boldsymbol\epsilon+\tau\boldsymbol y
    \label{eq:prelim_path}
\end{equation}
defines a training state with sample-wise velocity $\boldsymbol y-\boldsymbol\epsilon$. The standard CFM objective is
\begin{equation}
    \mathcal L_{\texttt{CFM}}(\theta)  =  \mathbb E\!\left[   \left\| \boldsymbol v_\theta
            (\boldsymbol z_\tau,\tau,\boldsymbol C)  -   (\boldsymbol y-\boldsymbol\epsilon)  \right\|_{\mathrm F}^{2}
    \right],
    \label{eq:cfm}
\end{equation}
where the expectation is over data--condition pairs $(\boldsymbol y,\boldsymbol C)$, source noise $\boldsymbol\epsilon$, and flow times $\tau\sim\rho$.
Here, $\rho$ is a prescribed distribution on $[0,1]$, and $\|\cdot\|_{\mathrm F}$ denotes the Frobenius norm. For fixed sampling distributions and under standard regularity conditions, this objective yields the same parameter gradients as the corresponding marginal FM
objective~\cite{lipman2023flow,tong2024tmlr-improving}.

\subsection{Problem Formulation}
\label{sec:problem}
We consider a target agent indexed by $i=0$ and $N$ neighboring agents indexed by $i=1,\ldots,N$.
The observed history of agent $i$ and the target's future trajectory are represented as
\begin{equation}
    \begin{aligned}
        \boldsymbol x^i
        &=
        \bigl[\boldsymbol x_t^i\bigr]_
        {t=-T_{\texttt{obs}}+1}^{0}
        \in\mathbb R^{T_{\texttt{obs}}\times d_{\texttt{in}}},
        \\
        \boldsymbol y
        &=
        \bigl[\boldsymbol y_t\bigr]_{t=1}^{T_{\texttt{pred}}}
        \in\mathbb R^{T_{\texttt{pred}}\times2},
    \end{aligned}
    \label{eq:prelim_trajectories}
\end{equation}
where $T_{\texttt{obs}}$ and $T_{\texttt{pred}}$ are the numbers of observed and future time steps, respectively, $d_{\texttt{in}}$ is the motion-feature dimension, and $\boldsymbol y_t$ denotes the target's two-dimensional position at future step $t$. The trajectory time $t$ is distinct from the flow time $\tau$.

Given the conditioning information $\boldsymbol C= (\boldsymbol x^0,\{\boldsymbol x^i\}_{i=1}^{N})$,
multimodal trajectory prediction aims to model $\mathcal P_1(\cdot\mid\boldsymbol C)$.
Since the same observations may admit multiple plausible futures, the predictor generates $K$ candidate trajectories $\{\hat{\boldsymbol y}_k\}_{k=1}^{K}$ to represent this uncertainty.

\section{Proposed Approach}
\label{sec:method}
\subsection{Framework Overview}
\begin{figure*}[t] 
    \centering 
    \includegraphics[width=\textwidth]{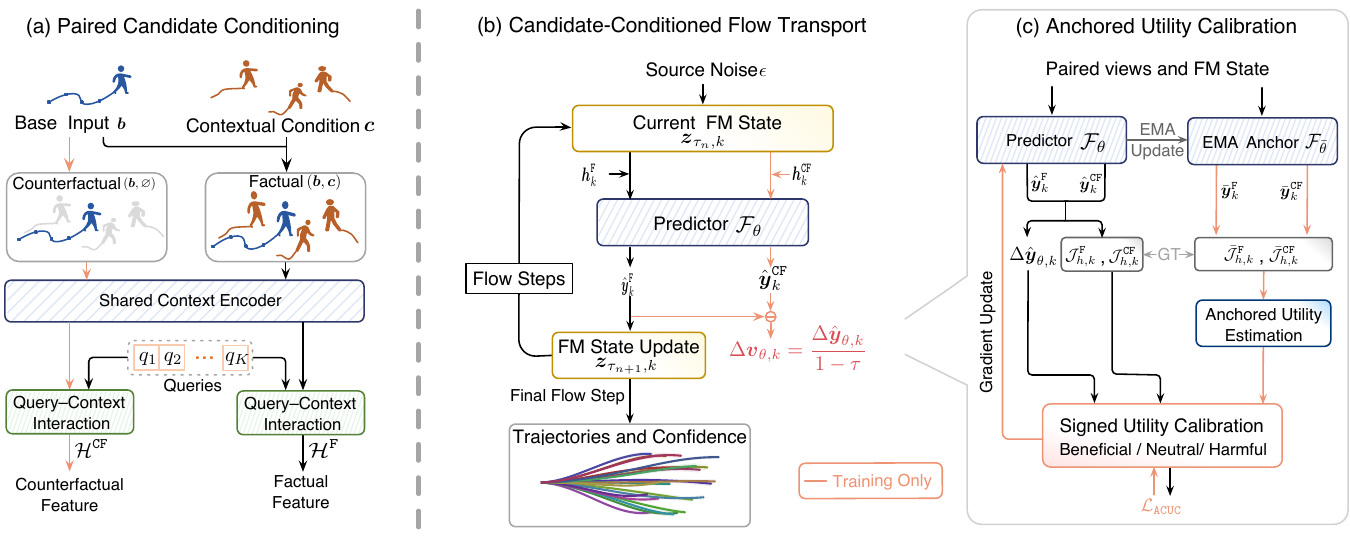} 
\caption{
Overview of \model.
(a) \textit{Paired Candidate Conditioning} extracts paired candidate-specific features with and without context using a shared encoder and queries.
(b) \textit{Candidate-Conditioned Flow Transport} iteratively generates trajectories with confidence scores from noise under factual conditioning. Paired predictions characterize contextual responses during training.
(c) \textit{Anchored Utility Calibration} estimates utility from task-error comparisons of the EMA anchor's paired predictions, guiding calibration to preserve beneficial gains and suppress harmful responses.}

\label{fig:framework} 
\end{figure*}
Fig.~\ref{fig:framework} provides an overview of \model. 
\textit{Paired Candidate Conditioning} (Fig.~\ref{fig:framework}(a)) constructs index-aligned factual and counterfactual features from the same base input, using a shared encoder and candidate queries while varying only context availability.
\textit{Candidate-Conditioned Flow Transport} (Fig.~\ref{fig:framework}(b)) recovers velocities from clean-trajectory estimates and integrates the factual field to generate $K$ trajectories with confidence scores. Paired predictions at matched flow states, times, and candidate indices characterize the contextual response during training.
\textit{Anchored Utility Calibration} (Fig.~\ref{fig:framework}(c)) compares ground-truth errors of an EMA anchor's own paired predictions across multiple horizons to estimate contextual utility. These estimates guide calibration to preserve beneficial gains; harmful responses are suppressed only when the trainable predictor's factual error exceeds its counterfactual error, and neutral effects receive no additional calibration constraints. 
Counterfactual comparisons and calibration are confined to training; inference uses only the factual branch.

\subsection{Paired Candidate Conditioning}
\label{sec:paired_conditioning}
To isolate the effect of context, we construct paired views that differ only in whether context is available. Following Sec.~\ref{sec:problem}, we take the target history as the base input $\boldsymbol b\triangleq\boldsymbol x^{0}$ and the neighboring histories as the contextual input $\boldsymbol c\triangleq\{\boldsymbol x^{i}\}_{i=1}^{N}$. The factual view retains both, whereas the counterfactual view removes $\boldsymbol c$ and leaves $\boldsymbol b$ unchanged:
\begin{equation}
    \mathcal V^{\texttt F}=(\boldsymbol b,\boldsymbol c),
    \qquad
    \mathcal V^{\texttt{CF}}=(\boldsymbol b,\varnothing).
    \label{eq:paired_views}
\end{equation}

\textbf{Shared context encoding.}
A shared encoder $g_{\theta}(\cdot)$ maps each view $r\in \{\texttt F,\texttt{CF}\}$ to a sequence of agent features:
\begin{equation}
    \begin{aligned}
        \boldsymbol E^r
        =g_\theta\!\left(\mathcal V^r;\boldsymbol M^r\right) = \bigl[
            \boldsymbol e_0^r,\ldots,\boldsymbol e_N^r
          \bigr]^\top
          \in\mathbb R^{(N+1)\times d},
    \end{aligned}
    \label{eq:paired_context_encoding}
\end{equation}
where $d$ is the feature dimension and $\boldsymbol e_0^r$ is the encoded target representation. The two views retain the same agent-slot layout. An availability mask $\boldsymbol M^r$ excludes unavailable
agents from attention; under the counterfactual view, only the target slot remains active. The mask is applied within the context encoder and the subsequent query--context interaction.

\textbf{Candidate-specific query conditioning (CQC).}
To construct candidate-indexed conditioning features, we introduce $K$ learnable queries $\mathcal Q=\{\boldsymbol q_k\}_{k=1}^{K}$, one per candidate slot. In each view, the $k$-th query, offset by the target feature, attends over the encoded agents to retrieve target-relevant context:
\begin{equation}
    \boldsymbol u_{k}^{r}
    =\texttt{MHA}\!\left(\boldsymbol q_k+\boldsymbol e_{0}^{r},\;\boldsymbol E^{r},\;\boldsymbol E^{r};\;\boldsymbol M^{r}\right),
    \label{eq:query_context_retrieval}
\end{equation}
where $\texttt{MHA}(\cdot,\cdot,\cdot;\boldsymbol M)$ denotes masked multi-head attention in query–key–value order. A gated residual connection adds the retrieved feature to the target representation:
\begin{equation}
    \boldsymbol h_{k}^{r}
    =\boldsymbol e_{0}^{r}+\gamma\,\texttt{LN}\!\left(\boldsymbol u_{k}^{r}\right),
    \qquad
    \gamma=\tanh(\alpha),
    \label{eq:candidate_condition}
\end{equation}
where $\texttt{LN}(\cdot)$ is layer normalization and $\alpha$ is a learnable scalar initialized to zero. 
Thus, $\boldsymbol h_k^r=\boldsymbol e_0^r$ at initialization, and the learnable gate subsequently controls the contribution of the query-retrieved residual to the encoded target representation.

\textbf{Index-aligned pairs.}
Collecting the features of each view gives the candidate-conditioning sets $\mathcal H^{r}=\{\boldsymbol h_{k}^{r}\}_{k=1}^{K}$. Since the encoder, the query--context interaction, and the queries $\boldsymbol q_k$ are shared across views, features with the same query index form a controlled pair $(\boldsymbol h_{k}^{\texttt F},\boldsymbol h_{k}^{\texttt{CF}})$.
This defines an index-wise correspondence without imposing a predefined semantic label on any candidate. 
During paired training, both views are evaluated at matched  flow states, flow times, and candidate indices, with the same realizations of stochastic network operations, including dropout.
Their prediction difference therefore characterizes the model's response to retaining or removing context under
these matched conditions.

\subsection{Candidate-Conditioned Flow Transport}
\label{sec:flow_transport}
Given the paired conditioning sets $\mathcal H^{\texttt F}$ and $\mathcal H^{\texttt{CF}}$, we generate $K$ candidate trajectories by transporting source noise along a learned velocity field (Fig.~\ref{fig:framework}(b)).
Let $\boldsymbol z_{\tau,k}$ denote the state of candidate $k$ at flow time $\tau$, and $\mathcal Z_\tau=\{\boldsymbol z_{\tau,k}\}_{k=1}^{K}$ the set of candidate states. 
Let $\mathcal T$ denote the sample-specific trajectory normalization, with inverse $\mathcal T^{-1}$, and define
$\boldsymbol y_{\mathrm n}=\mathcal T(\boldsymbol y)$. Flow states and clean-trajectory estimates are expressed in normalized coordinates.
During training, the linear path in Eq.~\eqref{eq:prelim_path} is instantiated as
$\boldsymbol z_{\tau,k} =(1-\tau)\boldsymbol\epsilon+\tau\boldsymbol y_{\mathrm n}$, with the same Gaussian noise realization shared across candidate slots. Task-level errors are evaluated after restoring predictions
to the original coordinates through $\mathcal T^{-1}$.

\textbf{Clean-trajectory parameterization.}
A shared predictor $\mathcal F_\theta$ jointly processes all candidates. For each view $r\in\{\texttt F,\texttt{CF}\}$,
\begin{equation}
    \bigl(\hat{\boldsymbol y}_{1\mid\tau,k}^{r},\,s_{\tau,k}^{r}\bigr)
    =\bigl[\mathcal F_\theta\!\left(\mathcal Z_\tau,\tau,\mathcal H^{r}\right)\bigr]_k,
    \label{eq:clean_prediction}
\end{equation}
where $[\cdot]_k$ selects the output of candidate $k$, $\hat{\boldsymbol y}_{1\mid\tau,k}^{r}$ estimates, at flow time $\tau$, the clean trajectory at the endpoint $\tau=1$, and $s_{\tau,k}^{r}$ is its confidence logit. The learned queries $\mathcal Q$ are additionally injected into the decoder to distinguish candidate slots, while attention across candidates incorporates information from the full hypothesis set into each prediction. 
The clean estimate yields the velocity as:
\begin{equation}
    \boldsymbol v_{\theta,k}^{r}(\tau)
    =\frac{\hat{\boldsymbol y}_{1\mid\tau,k}^{r}-\boldsymbol z_{\tau,k}}{1-\tau},
    \qquad 0\le\tau<1.
    \label{eq:candidate_velocity}
\end{equation}
Substituting $\boldsymbol y_{\mathrm n}$ for $\hat{\boldsymbol y}_{1\mid\tau,k}^{r}$ recovers the
sample-wise velocity $\boldsymbol y_{\mathrm n}-\boldsymbol\epsilon$. Consequently, the velocity error equals the clean-trajectory error scaled by $1/(1-\tau)$ in normalized coordinates. 
This parameterization also permits task-level errors to be evaluated at sampled flow times after restoring the
clean estimates to the original coordinates.

\textbf{Paired contextual response.}
During paired training, the two views are evaluated at the same flow state, flow time, and candidate index. The shared state therefore cancels in the velocity difference, and the contextual velocity response reduces to a rescaled change in the clean prediction:
\begin{equation}
    \begin{aligned}
        \Delta\boldsymbol v_{\theta,k}(\tau)
        &=\boldsymbol v_{\theta,k}^{\texttt F}(\tau)-\boldsymbol v_{\theta,k}^{\texttt{CF}}(\tau)
        =\frac{\Delta\hat{\boldsymbol y}_{\theta,k}(\tau)}{1-\tau},\\
        \Delta\hat{\boldsymbol y}_{\theta,k}(\tau)
        &\triangleq\hat{\boldsymbol y}_{1\mid\tau,k}^{\texttt F}-\hat{\boldsymbol y}_{1\mid\tau,k}^{\texttt{CF}}.
    \end{aligned}
    \label{eq:contextual_response}
\end{equation}
Whether this response benefits the task is assessed by the EMA anchor in the next subsection.

\textbf{Inference.}
At inference, only the factual velocity field is used. All candidates start from a common noise sample, $\boldsymbol z_{0,k}=\boldsymbol\epsilon\sim\mathcal P_0=\mathcal N(\boldsymbol 0,\boldsymbol I)$, and are integrated with $S$ uniform Euler steps, $\tau_n=n/S$ and $\Delta\tau=1/S$:
\begin{equation}
    \boldsymbol z_{\tau_{n+1},k}
    =\boldsymbol z_{\tau_n,k}+\Delta\tau\,\boldsymbol v_{\theta,k}^{\texttt F}(\tau_n),
    \qquad n=0,\ldots,S-1.
    \label{eq:flow_update}
\end{equation}
With shared initial noise, candidate-specific queries distinguish prediction slots through both contextual
retrieval and their direct injection into the decoder, enabling different trajectories to evolve from a common
initial state.
At the last step, $1-\tau_{S-1}=\Delta\tau$, so the Euler update lands exactly on the clean estimate, $\boldsymbol z_{\tau_S,k}=\hat{\boldsymbol y}_{1\mid\tau_{S-1},k}^{\texttt F}$. The terminal states are mapped back to the original coordinates to give $\{\hat{\boldsymbol y}_k\}_{k=1}^{K}$, and the confidence scores are the softmax of the logits $s_{\tau_{S-1},k}^{\texttt F}$ from the same evaluation (Eq.~\eqref{eq:candidate_confidence} in Sec.~\ref{sec:learning_inference}). No counterfactual prediction, EMA anchor, or utility computation is required.

\subsection{Anchored Utility Calibration}
\label{sec:acuc}
The contextual response characterized in Sec.~\ref{sec:flow_transport} does not by itself indicate whether context improves prediction. For a given candidate and prediction horizon, context may supply informative evidence, exert negligible influence, or introduce a detrimental perturbation. We therefore assess its task-level utility through an EMA anchor and use the resulting estimates to preserve beneficial gains and suppress harmful responses across prediction horizons (Fig.~\ref{fig:framework}(c)).

\textbf{Calibration target.}
We calibrate clean-trajectory predictions. Eq.~\eqref{eq:contextual_response} relates the
clean-trajectory and velocity responses in normalized coordinates through the factor $1/(1-\tau)$.
Calibration losses are evaluated in the original coordinates without applying this time-dependent factor.
During calibration, counterfactual estimates serve as detached references through the stop-gradient operator $\texttt{sg}(\cdot)$~\cite{adiban2025s}, which keeps the forward value but blocks the gradient, so that calibration gradients flow only through the factual branch.

\textbf{EMA-anchored utility estimation.}
We maintain a slowly evolving anchor $\mathcal F_{\bar\theta}$, initialized from the trainable predictor and updated after each optimization step:
\begin{equation}
    \bar\theta
    \leftarrow
    \beta\bar\theta+(1-\beta)\theta,
    \qquad 0\leq\beta<1.
    \label{eq:ema_update}
\end{equation}
The anchor receives no gradients. It evaluates the same candidate states and flow time using its own conditioning features:
\begin{equation}
\bigl(\bar{\boldsymbol y}_{1\mid\tau,k}^{r},\,\bar s_{\tau,k}^{r}\bigr) =
    \bigl[
        \mathcal F_{\bar\theta}\!\left(
            \mathcal Z_\tau,\tau,\bar{\mathcal H}^{r}
        \right)
    \bigr]_k,
    \label{eq:anchor_paired_predictions}
\end{equation}
where $r\in\{\texttt F,\texttt{CF}\}$ and $\bar{\mathcal H}^{r}=\{\bar{\boldsymbol h}_k^r\}_{k=1}^{K}$ is computed with the EMA copies of the encoder and queries. Only the trajectory outputs are used for utility estimation. The paired factual and counterfactual evaluations of both models share the same stochastic realization, including dropout.

Let $\mathbb H\subseteq\{1,\ldots,T_{\texttt{pred}}\}$ denote the calibration horizons. For a horizon $h\in\mathbb H$, we define the task-level prediction error
\begin{equation}
    \mathcal J(\hat{\boldsymbol y},\boldsymbol y;h)
    =\sum_{t=1}^{h}w_t^{(h)}\,\ell\!\left(\hat{\boldsymbol y}_t,\boldsymbol y_t\right).
    \label{eq:horizon_errors}
\end{equation}
For trajectory prediction, we use the Euclidean displacement error $\ell(\boldsymbol a,\boldsymbol b)
=\|\boldsymbol a-\boldsymbol b\|_2$. The nonnegative weights satisfy $\sum_{t=1}^{h}w_t^{(h)}=1$.
Uniform weights $w_t^{(h)}=1/h$ yield ADE, whereas $w_h^{(h)}=1$ and zero weights at earlier steps yield FDE. Both weighting schemes are used for utility estimation and calibration.
All errors are evaluated in the original trajectory coordinates. The paired task errors of the trainable predictor and the anchor are
\begin{equation}
    \begin{aligned}
        \mathcal J_{h,k}^{r}
        &=
        \mathcal J\!\left(
            \mathcal T^{-1}\!\left(
                \hat{\boldsymbol y}_{1\mid\tau,k}^{r}
            \right),
            \boldsymbol y;h
        \right),\\
        \bar{\mathcal J}_{h,k}^{r}
        &=
        \mathcal J\!\left(
            \mathcal T^{-1}\!\left(
                \bar{\boldsymbol y}_{1\mid\tau,k}^{r}
            \right),
            \boldsymbol y;h
        \right).
    \end{aligned}
    \label{eq:anchor_errors}
\end{equation}
The construction below is applied separately to each weighting scheme. Sample and weighting indices, as well as the dependence on $\tau$, are omitted for brevity.

At each horizon, the candidate with the lowest anchor counterfactual error is taken as the reference,
\begin{equation}
    k_h^\star=\arg\min_{k\in\{1,\ldots,K\}}\bar{\mathcal J}_{h,k}^{\texttt{CF}}.
    \label{eq:protected_candidate}
\end{equation}
This selection anchors the comparison to the EMA model's lowest-error counterfactual hypothesis at the specified
horizon and weighting scheme. Keeping this index fixed across factual and counterfactual predictions avoids attributing a change in candidate selection to a change in contextual utility.
The same index is used for both the anchor and the trainable predictor, although it may differ across horizons and weighting schemes. The anchor-estimated contextual gain is
\begin{equation}
    \bar G_h=\bar{\mathcal J}_{h,k_h^\star}^{\texttt{CF}}-\bar{\mathcal J}_{h,k_h^\star}^{\texttt F},
    \label{eq:anchor_gain}
\end{equation}
where a positive value means that context reduces the task error of the reference candidate and a negative value means that context increases this error. 
We define a stabilized relative error reduction by normalizing the gain by the counterfactual reference error floored at $\varsigma$:
\begin{equation}
    u_h=\frac{\bar G_h}{\max\!\left(\bar{\mathcal J}_{h,k_h^\star}^{\texttt{CF}},\,\varsigma\right)},
    \label{eq:utility_sign}
\end{equation}
with $\varsigma>0$ for numerical stability. Given a threshold $\delta\ge0$, the contextual effect is classified as
\begin{equation}
    \underbrace{u_h>\delta}_{\text{beneficial}},
    \qquad
    \underbrace{|u_h|\le\delta}_{\text{neutral}},
    \qquad
    \underbrace{u_h<-\delta}_{\text{harmful}}.
    \label{eq:utility_partition}
\end{equation}
The neutral band excludes small relative error changes from calibration, and samples without available context are also excluded. The anchor supplies the reference candidate, the relative utility estimate, and the target gain magnitude.
These quantities guide calibration, whose gradients propagate through the trainable predictor's factual outputs.

\textbf{Signed utility calibration.}
Let $\Omega$ collect the sample--horizon--weighting comparisons with available context in a minibatch. Candidate selections and binary masks are treated as constants during each backward pass. At the reference candidate, the trainable predictor's own contextual gain is
\begin{equation}
    G_h=\texttt{sg}\!\left(\mathcal J_{h,k_h^\star}^{\texttt{CF}}\right)-\mathcal J_{h,k_h^\star}^{\texttt F}.
    \label{eq:online_gain}
\end{equation}
For beneficial effects, let $m_h^{+}=\mathbb I[u_h>\delta]$, where $\mathbb I[\cdot]$ is the indicator function. The positive term penalizes a shortfall relative to the anchor-estimated gain,
\begin{equation}
    \mathcal L^{+}
    =\frac{\displaystyle\sum_{\Omega}m_h^{+}\,\bigl[\bar G_h-G_h\bigr]_{+}}
    {\displaystyle\max\!\Bigl(\sum_{\Omega}m_h^{+},\,1\Bigr)},
    \label{eq:beneficial_loss}
\end{equation}
where $[x]_{+}=\max(x,0)$. Each active term vanishes once $G_h\ge\bar G_h$, which encourages gain preservation without requiring the predictor to match the anchor's trajectory.

For harmful effects, calibration reduces the distance between the factual estimate and its detached counterfactual reference. Reusing the displacement measure in Eq.~\eqref{eq:horizon_errors}, the response magnitude at the reference candidate in the original coordinates is
\begin{equation}
    R_h=
    \mathcal J\!\left(
        \mathcal T^{-1}\!\left(
            \hat{\boldsymbol y}_{1\mid\tau,k_h^\star}^{\texttt F}
        \right),
        \texttt{sg}\!\left(
            \mathcal T^{-1}\!\left(
                \hat{\boldsymbol y}_{1\mid\tau,k_h^\star}^{\texttt{CF}}
            \right)
        \right);h
    \right),
    \label{eq:harmful_response}
\end{equation}
that is, the weighted factual--counterfactual displacement, with the counterfactual estimate as the second argument. 
Suppression is active only if the anchor identifies a harmful effect and the trainable predictor's factual error still exceeds its counterfactual error,
\begin{equation}
    m_h^{-} =
    \mathbb I[u_h<-\delta]\;
    \mathbb I\!\left[
        \mathcal J_{h,k_h^\star}^{\texttt F}
        >
        \mathcal J_{h,k_h^\star}^{\texttt{CF}}
    \right].
    \label{eq:negative_gate}
\end{equation}
The negative term is
\begin{equation}
    \mathcal L^{-}
    =\frac{\displaystyle\sum_{\Omega}m_h^{-}R_h}
    {\displaystyle\max\!\Bigl(\sum_{\Omega}m_h^{-},\,1\Bigr)}.
    \label{eq:harmful_loss}
\end{equation}
The second gate deactivates the negative calibration term whenever the factual error is no greater than the counterfactual error.
Within each sample--horizon--weighting comparison, the calibration penalty is evaluated at the anchor-selected candidate. Other candidates are not included in that comparison, although shared parameters and interactions across candidates may propagate training effects. For neutral comparisons, both masks are zero, and
neither calibration term contributes directly. The two terms are averaged with equal weight,
\begin{equation}
    \mathcal L_{\texttt{ACUC}}=\tfrac{1}{2}\bigl(\mathcal L^{+}+\mathcal L^{-}\bigr).
    \label{eq:acuc_loss}
\end{equation}
Each term is averaged over its own active comparisons and is zero when none are active.
This normalization accounts for differences in the numbers of beneficial and actively harmful comparisons. The calibration term is combined with the base regression and confidence objectives in Sec.~\ref{sec:learning_inference}.

\subsection{Learning Objective and Inference}
\label{sec:learning_inference}
We combine supervision of clean-trajectory estimates and candidate confidence with contextual utility calibration at sampled flow states, without integrating the flow during training.

\textbf{Base prediction objective.}
For each training sample, we draw $\tau\sim\rho$ and $\boldsymbol\epsilon\sim\mathcal P_0$ and construct the candidate states $\mathcal Z_\tau$ using the linear interpolation in Eq.~\eqref{eq:prelim_path}.
Context dropout selects the counterfactual view with probability $p_{\texttt{drop}}$ and the factual view otherwise. Let $r_{\mathrm b}\in\{\texttt F,\texttt{CF}\}$
denote the selected view. The base objective supervises this view, whereas utility calibration uses both views at the same flow states. 
The base objective also supervises counterfactual predictions used as calibration references.

Winner-takes-all regression uses the task error in Eq.~\eqref{eq:horizon_errors} with uniform full-horizon weights $w_t^{(T_{\texttt{pred}})}=1/T_{\texttt{pred}}$ to select the candidate with the lowest error in the original coordinates:
\begin{equation}
    k_{\mathrm b}^{\star}
    =\arg\min_{k\in\{1,\ldots,K\}}\mathcal J_{T_{\texttt{pred}},k}^{r_{\mathrm b}}.
    \label{eq:base_candidate_assignment}
\end{equation}
Only the assigned candidate contributes directly to the base trajectory-regression term for each training sample.
The assignment is computed from the trainable predictor under the sampled view, independently of the anchor-based reference $k_h^\star$ in Eq.~\eqref{eq:protected_candidate}. The two indices need not coincide, and the assignment
is treated as fixed during backpropagation.

The confidence logits in Eq.~\eqref{eq:clean_prediction} define a categorical distribution over candidates,
\begin{equation}
    p_{\tau,k}^{r}=\frac{\exp\!\bigl(s_{\tau,k}^{r}\bigr)}{\sum_{j=1}^{K}\exp\!\bigl(s_{\tau,j}^{r}\bigr)},
    \label{eq:candidate_confidence}
\end{equation}
which is trained to identify the assigned candidate. The regression and confidence losses are
\begin{equation}
    \begin{aligned}
        \mathcal L_{\texttt{reg}}&=T_{\texttt{pred}}\,\mathbb E\!\left[\mathcal J_{T_{\texttt{pred}},k_{\mathrm b}^{\star}}^{r_{\mathrm b}}\right],\\
        \mathcal L_{\texttt{cls}}&=-\mathbb E\!\left[\log p_{\tau,k_{\mathrm b}^{\star}}^{r_{\mathrm b}}\right],
    \end{aligned}
    \label{eq:base_prediction_losses}
\end{equation}
where the expectations are over training samples, flow times $\tau\sim\rho$, source noise, and context dropout, and are estimated by minibatch averages. The factor $T_{\texttt{pred}}$ converts the average displacement error into the cumulative trajectory error.

\textbf{Relation to conditional flow matching.}
The connection to standard CFM follows from the clean-trajectory parameterization.
For a fixed candidate $k$, conditioning view $r$, and flow time $\tau<1$, the linear path in normalized coordinates gives
\begin{equation}
    \begin{aligned}
        \left\|
            \boldsymbol v_{\theta,k}^{r}(\tau)
            -(\boldsymbol y_{\mathrm n}
            -\boldsymbol\epsilon)
        \right\|_{\mathrm F}^{2}
        =
        \frac{
            \left\|
                \hat{\boldsymbol y}_{1\mid\tau,k}^{r}
                -\boldsymbol y_{\mathrm n}
            \right\|_{\mathrm F}^{2}
        }{(1-\tau)^2}.
    \end{aligned}
    \label{eq:cfm_clean}
\end{equation}
Thus, the corresponding squared CFM objective applies an explicit time-dependent weight $(1-\tau)^{-2}$ to the clean-prediction error. This weight grows as $\tau$ approaches one.

Our regression objective in Eq.~\eqref{eq:base_prediction_losses} uses unsquared
Euclidean displacements in the original trajectory coordinates, omits this explicit time-dependent weighting, and applies the best-candidate assignment in
Eq.~\eqref{eq:base_candidate_assignment}. It constitutes a task-specific training objective for the clean-trajectory flow parameterization. The velocity field is optimized through the clean predictions from which it is recovered.

\textbf{Overall objective.}
We combine the base prediction losses with signed utility calibration:
\begin{equation}
    \mathcal L=\lambda_{\texttt{reg}}\mathcal L_{\texttt{reg}}+\lambda_{\texttt{cls}}\mathcal L_{\texttt{cls}}+\lambda_{\texttt{ACUC}}\mathcal L_{\texttt{ACUC}},
    \label{eq:total_objective}
\end{equation}
where the nonnegative weights balance regression, confidence supervision, and calibration. Here $\lambda_{\texttt{ACUC}}$ denotes the calibration weight active at the current training stage, and its dependence on the training epoch is omitted for brevity. The base losses evaluate accuracy and confidence under the sampled view, whereas $\mathcal L_{\texttt{ACUC}}$ constrains the task-level effect of introducing context through paired comparisons.

Stop-gradient acts only on counterfactual references inside the calibration objective. Consequently, when $r_{\mathrm b}=\texttt{CF}$, the counterfactual branch receives gradients from $\mathcal L_{\texttt{reg}}$ and $\mathcal L_{\texttt{cls}}$. Candidate assignments and calibration masks are fixed during backpropagation, and no gradients enter the EMA anchor, which is updated by Eq.~\eqref{eq:ema_update} after each optimization step.

\textbf{Inference.}
At inference, generation follows the factual flow path of Sec.~\ref{sec:flow_transport}, yielding $K$ candidate trajectories $\{\hat{\boldsymbol y}_k\}_{k=1}^{K}$ with confidence scores $p_k=p_{\tau_{S-1},k}^{\texttt F}$ from the final predictor evaluation; when a single prediction is required, we select the candidate with the highest confidence. 
Inference requires neither counterfactual predictions nor EMA anchor evaluations; utility estimation and calibration are confined to training.

\section{Experiments}
\subsection{Setup}
\subsubsection{Datasets} 
We evaluate \model\ on three trajectory prediction benchmarks: ETH/UCY~\cite{pellegrini2009you,lerner2007crowds}, the Stanford Drone Dataset (SDD)~\cite{robicquet2016learning}, and the NBA SportVU dataset~\cite{xu2022groupnet}.
ETH/UCY comprises five subsets: ETH, HOTEL, UNIV, ZARA1, and ZARA2.
We adopt the leave-one-out protocol.
We use observation/prediction lengths of 8/12 steps for ETH/UCY and SDD and 10/20 steps for NBA.

\subsubsection{Evaluation Metrics} 
Following prior work~\cite{fu2025moflow,xu2022groupnet}, we adopt best-of-20 evaluation and report the minimum average displacement error (minADE$_{20}$) and minimum final displacement error (minFDE$_{20}$).
For each test target, the two errors are minimized independently over the 20 candidates and then averaged
across test targets.


\subsubsection{Implementation Details} 
All experiments use one NVIDIA RTX PRO 6000 Blackwell GPU (96\,GB), with Python 3.10, PyTorch 2.11, and CUDA 12.8.
For ETH/UCY ablations, we use AdamW (batch size 128, weight decay $10^{-2}$, initial learning rate $10^{-4}$ to $2\times10^{-4}$ across subsets), training for 100 epochs on ETH and 50 on the remaining four subsets.
Default settings are $\beta=0.999$, $\delta=0.02$, and $p_{\texttt{drop}}=0.2$.
We use $K=20$ candidates, $\varsigma=10^{-6}$, and logit-normal flow-time sampling with location $-0.5$ and scale $1.5$.
Calibration uses $\mathbb H=\{4,8,12\}$ for ETH/UCY and SDD and $\{5,10,20\}$ for NBA, with $\lambda_{\texttt{reg}}=\lambda_{\texttt{cls}}=1$. We set $\lambda_{\texttt{ACUC}}=1$ for the first 20 epochs and 0 thereafter.
Inference uses 10 flow integration steps; evaluation uses a predictor EMA separate from the utility anchor. All results are averaged over 3 runs.

\subsection{Main Results}
\textbf{Evaluation on ETH\spc/\spc UCY.}
As detailed in Table~\ref{tab:ethucy}, we compare \model\ with 12 representative methods under both best-of-20 ($K=20$) and single-trajectory ($K=1$) evaluation. 
Under $K=20$, \model\ achieves the best average performance (\textbf{0.19\spc/\spc0.32}\,m), matching SingularTrajectory on average FDE at the reported precision; both metrics improve upon MoFlow's 0.21/0.34\,m.
At the subset level, \model\ achieves the best results on both metrics for HOTEL and ZARA1. It ties SocialVAE for the lowest ADE on UNIV and obtains the lowest ADE on ZARA2, where its FDE ties MoFlow. Under $K=1$, the top-ranked candidate of \model\ yields an average ADE/FDE of 0.51/1.06\,m, outperforming MoFlow, TUTR, and SocialVAE while trailing EqMotion and SingularTrajectory. These results show that \model's gains are most consistent in the multimodal setting.

\begin{table*}[t]
\setlength{\abovecaptionskip}{0.1cm}
\setlength{\belowcaptionskip}{-0.1cm}
\centering
\caption{Comparison with representative methods on the ETH\spc/\spc UCY benchmark. Results are reported as $\mathrm{minADE}_{K}/\mathrm{minFDE}_{K}$ in \textit{meters}, where $K$ denotes the number of candidate trajectories evaluated. Lower is better. \textbf{Bold}: best; \underline{underline}: second best. }
\label{tab:ethucy}
\setlength{\tabcolsep}{0.06in}
\renewcommand{\arraystretch}{1.3}
\begin{adjustbox}{max width=\linewidth}
\begin{tabular}{l|cc|cc|cc|cc|cc|cc}
\hline
\multicolumn{1}{c|}{\multirow{2}{*}{\textbf{Method}}} & \multicolumn{2}{c|}{\textbf{ETH}} & \multicolumn{2}{c|}{\textbf{HOTEL}} & \multicolumn{2}{c|}{\textbf{UNIV}} & \multicolumn{2}{c|}{\textbf{ZARA1}} & \multicolumn{2}{c|}{\textbf{ZARA2}} & \multicolumn{2}{c}{\textbf{AVG}} \\
\cline{2-13}
& \rule[-1.0ex]{0pt}{3.2ex}$K{=}20$ & \multicolumn{1}{c|}{$K{=}1$} & $K{=}20$ & \multicolumn{1}{c|}{$K{=}1$} & $K{=}20$ & \multicolumn{1}{c|}{$K{=}1$} & $K{=}20$ & \multicolumn{1}{c|}{$K{=}1$} & $K{=}20$ & \multicolumn{1}{c|}{$K{=}1$} & $K{=}20$ & $K{=}1$ \\
\hline
Social-GAN~\cite{gupta2018social} {\scriptsize\texttt{(CVPR'18)}} 
& 0.87\spc/\spc1.62 & 1.13\spc/\spc2.21
& 0.67\spc/\spc1.37 & 1.01\spc/\spc2.18
& 0.76\spc/\spc1.52 & 0.60\spc/\spc1.28
& 0.35\spc/\spc0.68 & \underline{0.42}\spc/\spc\underline{0.91}
& 0.42\spc/\spc0.84 & 0.52\spc/\spc1.11
& 0.61\spc/\spc1.21 & 0.74\spc/\spc1.54 
\\
STGCNN~\cite{mohamed2020social} {\scriptsize\texttt{(CVPR'20)}}
& 0.74\spc/\spc1.21 & 1.04\spc/\spc1.88
& 0.41\spc/\spc0.67 & 0.82\spc/\spc1.53
& 0.49\spc/\spc0.91 & 0.74\spc/\spc1.42
& 0.33\spc/\spc0.52 & 0.65\spc/\spc1.21
& 0.30\spc/\spc0.48 & 0.56\spc/\spc1.05
& 0.45\spc/\spc0.76 & 0.76\spc/\spc1.42 
\\
PECNet~\cite{mangalam2020not} {\scriptsize\texttt{(ECCV'20)}} 
&0.62\spc/\spc1.12    &1.15\spc/\spc2.60
&0.22\spc/\spc0.34    &0.65\spc/\spc1.42
&0.32\spc/\spc0.55    &0.88\spc/\spc1.95
&0.24\spc/\spc0.42    &0.80\spc/\spc1.81
&0.18\spc/\spc0.29    &0.63\spc/\spc1.48
&0.32\spc/\spc0.54    &0.82\spc/\spc1.85 
\\
AgentFormer~\cite{yuan2021agentformer}
{\scriptsize\texttt{(ICCV'21)}}
& 0.46\spc/\spc0.76 & 1.09\spc/\spc2.19
& 0.15\spc/\spc0.26 & 0.60\spc/\spc1.34
& 0.26\spc/\spc0.46 & 1.07\spc/\spc2.41
& 0.18\spc/\spc  \underline{0.30} & 0.53\spc/\spc1.15
& 0.14\spc/\spc0.24 & 0.81\spc/\spc1.90
& 0.24\spc/\spc0.40 & 0.82\spc/\spc1.80
\\
MID~\cite{gu2022stochastic} {\scriptsize\texttt{(CVPR'22)}} 
& 0.44\spc/\spc0.79 & 1.04\spc/\spc2.32
& 0.16\spc/\spc0.26 & 0.54\spc/\spc1.24
&  \underline{0.23}\spc/\spc0.44 & 0.70\spc/\spc1.63
& 0.19\spc/\spc0.37 & 0.61\spc/\spc1.47
& 0.16\spc/\spc0.31 & 0.55\spc/\spc1.33
& 0.24\spc/\spc0.43 & 0.69\spc/\spc1.60 
\\
SocialVAE~\cite{xu2022socialvae} {\scriptsize\texttt{(ECCV'22)}}
& 0.43\spc/\spc0.62 & 1.11\spc/\spc2.27
& 0.14\spc/\spc0.19 & 0.43\spc/\spc0.91
& \textbf{0.22}\spc/\spc \textbf{0.37} & 0.71\spc/\spc1.55
& 0.18\spc/\spc  \underline{0.30} & 0.60\spc/\spc1.35
& \underline{0.13}\spc/\spc \underline{0.23} & 0.45\spc/\spc1.03
& 0.22\spc/\spc \underline{0.34} & 0.66\spc/\spc1.42
\\
NPSN~\cite{bae2022non} {\scriptsize\texttt{(CVPR'22)}}
& \underline{0.36}\spc/\spc0.59 & 1.12\spc/\spc2.20
& 0.16\spc/\spc0.25 & 0.71\spc/\spc1.51
&  \underline{0.23}\spc/\spc \underline{0.39} & 0.83\spc/\spc1.79
& 0.18\spc/\spc0.32 & 0.78\spc/\spc1.68
& 0.14\spc/\spc0.25 & 0.41\spc/\spc0.87
& \underline{0.21}\spc/\spc0.36 & 0.77\spc/\spc1.61
\\
EqMotion~\cite{xu2023eqmotion} {\scriptsize\texttt{(CVPR'23)}}
& 0.40\spc/\spc0.61               & 0.96\spc/\spc1.92 
&\underline{0.12}\spc/\spc0.18    & \underline{0.30}\spc/\spc0.58 
&  \underline{0.23}\spc/\spc0.43               & \textbf{0.50}\spc/\spc \textbf{1.10} 
& 0.18\spc/\spc0.32                & \textbf{0.39}\spc/\spc \textbf{0.86}
& \underline{0.13}\spc/\spc \underline{0.23}    & \textbf{0.30}\spc/\spc \textbf{0.68}
& \underline{0.21}\spc/\spc0.35    & \underline{0.49}\spc/\spc\underline{1.03}
\\
TUTR~\cite{shi2023trajectory} {\scriptsize\texttt{(ICCV'23)}} 
& 0.45\spc/\spc0.61    & 1.42\spc/\spc2.80
& 0.13\spc/\spc0.20    & 0.34\spc/\spc0.66
& 0.24\spc/\spc0.45    & 0.61\spc/\spc1.33
& 0.19\spc/\spc0.36    & 0.47\spc/\spc1.02
& 0.15\spc/\spc0.26    & 0.34\spc/\spc0.74
& 0.23\spc/\spc0.38    & 0.64\spc/\spc1.31 
\\
EigenTrajectory~\cite{bae2023eigentrajectory} {\scriptsize\texttt{(ICCV'23)}} 
& \underline{0.36}\spc/\spc \underline{0.53} & 0.95\spc/\spc2.09
& \underline{0.12}\spc/\spc0.19 & 0.31\spc/\spc0.60
& 0.24\spc/\spc0.43 & \underline{0.57}\spc/\spc1.21
& 0.19\spc/\spc0.33 & 0.47\spc/\spc1.03
& 0.14\spc/\spc0.24 & 0.35\spc/\spc0.76
& \underline{0.21}\spc/\spc \underline{0.34} & 0.53\spc/\spc1.14 
\\
SingularTrajectory~\cite{bae2024singulartrajectory} {\scriptsize\texttt{(CVPR'24)}} 
&\textbf{0.35}\spc/\spc\textbf{0.42}    & \textbf{0.72}\spc/\spc \textbf{1.23}      
&0.13\spc/\spc0.19     & \textbf{0.27}\spc/\spc \textbf{0.50}        
&0.25\spc/\spc0.44     &\underline{0.57}\spc/\spc \underline{1.12}        
&0.19\spc/\spc0.32     &0.44\spc/\spc 0.93       
&0.15\spc/\spc0.25     & 0.35\spc/\spc0.73       
&\underline{0.21}\spc/\spc \textbf{0.32}     &\textbf{0.47}\spc/\spc \textbf{0.90}
\\
MoFlow~\cite{fu2025moflow} {\scriptsize\texttt{(CVPR'25)}}
& 0.40\spc/\spc0.58                             & 1.03\spc/\spc1.85
& \underline{0.12}\spc/\spc \underline{0.17}    & \underline{0.30}\spc/\spc0.57
& 0.25\spc/\spc0.41                             & 0.79\spc/\spc1.53
& \underline{0.17}\spc/\spc \underline{0.30}    & 0.45\spc/\spc0.99
& \underline{0.13}\spc/\spc \textbf{0.22}                   & 0.36\spc/\spc0.78
&\underline{0.21}\spc/\spc \underline{0.34}    & 0.59\spc/\spc1.14 \\
\hline
\rowcolor{lightgray}
\textbf{Ours (\model)} 
&\underline{0.36}\spc/\spc 0.55          & \underline{0.93}\spc/\spc \underline{1.84}
& \textbf{0.11}\spc/\spc \textbf{0.16}   & 0.32\spc/\spc \underline{0.56}
&\textbf{0.22}\spc/\spc \underline{0.39} &\underline{0.57}\spc/\spc1.23
& \textbf{0.16}\spc/\spc \textbf{0.29} & 0.43\spc/\spc0.94
&\textbf{0.12}\spc/\spc \textbf{0.22} & \underline{0.32}\spc/\spc \underline{0.72}
& \textbf{0.19}\spc/\spc \textbf{0.32} & 0.51\spc/\spc 1.06 \\
\hline
\end{tabular}
\end{adjustbox}
\end{table*}

\textbf{Evaluation on NBA.}
To evaluate \model\ in highly interactive scenarios, we further conduct experiments on the NBA dataset. Following prior work~\cite{mao2023leapfrog,fu2025moflow}, we observe 10 time steps and predict 20 time steps. As shown in Table~\ref{tab:nba}, \model\ achieves the best or tied-best performance at 2.0\,s (\textbf{0.33}\spc/\spc\textbf{0.46}), 3.0\,s (\textbf{0.50}\spc/\spc\textbf{0.67}), and 4.0\,s (\textbf{0.69}\spc/\spc\textbf{0.86}), and is comparable to the best-performing NMRF at 1.0\,s. At 4.0\,s, MoFlow obtains 0.71/0.87\,m.
A possible explanation for these gains is that the proposed cross-horizon contextual utility calibration mechanism mitigates the adverse impact of complex interactions on long-horizon prediction.

\begin{table}[!t]
\setlength{\abovecaptionskip}{0.1cm}
\setlength{\belowcaptionskip}{-0.1cm}
\centering
\caption{
Comparison with representative methods on NBA. Each entry reports minADE$_{20}$\spc/\spc minFDE$_{20}$ in meters at the corresponding prediction horizon. \textbf{Bold}: best; \underline{underline}: second best.}
\label{tab:nba}
\setlength{\tabcolsep}{0.035in}
\renewcommand{\arraystretch}{1.25}
\begin{adjustbox}{max width=\columnwidth}
\begin{tabular}{l|cccc}
\hline
\textbf{Method}
& \textbf{1.0s}
& \textbf{2.0s}
& \textbf{3.0s}
& \textbf{4.0s} \\ \hline
Social-GAN~\cite{gupta2018social} {\scriptsize\texttt{(CVPR'18)}} 
& 0.41\spc/\spc0.62
& 0.81\spc/\spc1.32
& 1.19\spc/\spc1.94
& 1.59\spc/\spc2.41 \\
STGCNN~\cite{mohamed2020social} {\scriptsize\texttt{(CVPR'20)}}
& 0.34\spc/\spc0.48
& 0.71\spc/\spc0.94
& 1.09\spc/\spc1.77
& 1.53\spc/\spc2.26 \\
Trajectron++~\cite{salzmann2020trajectron++} {\scriptsize\texttt{(ECCV'20)}} 
& 0.30\spc/\spc0.38
& 0.59\spc/\spc0.82
& 0.85\spc/\spc1.24
& 1.15\spc/\spc1.57 \\
MemoNet~\cite{xu2022remember} {\scriptsize\texttt{(CVPR'22)}} 
& 0.38\spc/\spc0.56
& 0.71\spc/\spc1.14
& 1.00\spc/\spc1.57
& 1.25\spc/\spc1.47 \\
NPSN~\cite{bae2022non} {\scriptsize\texttt{(CVPR'22)}}
& 0.35\spc/\spc0.58
& 0.68\spc/\spc1.23
& 1.01\spc/\spc1.76
& 1.31\spc/\spc1.79 \\
GroupNet~\cite{xu2022groupnet} {\scriptsize\texttt{(CVPR'22)}} 
& 0.26\spc/\spc0.34
& 0.49\spc/\spc0.70
& 0.73\spc/\spc1.02
& 0.96\spc/\spc1.30 \\
MID~\cite{gu2022stochastic} {\scriptsize\texttt{(CVPR'22)}}
& 0.28\spc/\spc0.37
& 0.51\spc/\spc0.72
& 0.71\spc/\spc0.98
& 0.96\spc/\spc1.27 \\
LED~\cite{mao2023leapfrog} {\scriptsize\texttt{(CVPR'23)}}
& 0.18\spc/\spc0.27
& 0.37\spc/\spc0.56
& 0.58\spc/\spc0.84
& 0.81\spc/\spc1.10 \\
MART~\cite{lee2024mart} {\scriptsize\texttt{(ECCV'24)}}
& 0.18\spc/\spc0.26
& 0.35\spc/\spc0.50
& 0.54\spc/\spc\underline{0.71}
& 0.73\spc/\spc0.90 \\
NMRF~\cite{fang2025neuralized} {\scriptsize\texttt{(ICLR'25)}} 
& \textbf{0.16}\spc/\spc\textbf{0.24}
& \underline{0.34}\spc/\spc0.50
& 0.53\spc/\spc0.75
& 0.75\spc/\spc0.97\\
MoFlow~\cite{fu2025moflow} {\scriptsize\texttt{(CVPR'25)}} 
& 0.18\spc/\spc\underline{0.25}
& \underline{0.34}\spc/\spc\underline{0.47}
& \underline{0.52}\spc/\spc\textbf{0.67}
& \underline{0.71}\spc/\spc \underline{0.87} \\
\hline
\rowcolor{lightgray} \textbf{Ours (\model)}
& \underline{0.17}\spc/\spc\textbf{0.24}
& \textbf{0.33}\spc/\spc\textbf{0.46}
& \textbf{0.50}\spc/\spc\textbf{0.67}
& \textbf{0.69}\spc/\spc\textbf{0.86}
\\
\hline
\end{tabular}
\end{adjustbox}
\end{table}


\begin{table}[!t]
\setlength{\abovecaptionskip}{0.1cm}
\setlength{\belowcaptionskip}{-0.1cm}
\centering
\caption{
Comparison with representative methods on SDD. Each entry reports minADE$_{20}$\spc/\spc minFDE$_{20}$ in \textit{pixels} over the full prediction horizon. Lower is better. \textbf{Bold}: best; \underline{underline}: second best.}
\label{tab:sdd}
\setlength{\tabcolsep}{0.065in}
\renewcommand{\arraystretch}{1.25}
\setlength{\sddwidth}{%
    \dimexpr\columnwidth-8\tabcolsep-3\arrayrulewidth\relax }
\begin{tabular}{
    >{\raggedright\arraybackslash}m{0.35\sddwidth}|
    >{\centering\arraybackslash}m{0.18\sddwidth}|
    >{\centering\arraybackslash}m{0.18\sddwidth}|
    >{\centering\arraybackslash}m{0.25\sddwidth} }
\hline
\textbf{Method}
& \textbf{Venue} & \textbf{Year}
& \textbf{ADE\spc/\spc FDE}
\\
\hline
Social-GAN~\cite{gupta2018social} & CVPR  &2018   & 27.23\spc/\spc41.44 \\
SoPhie~\cite{sadeghian2019sophie} & CVPR   &2019     & 16.27\spc/\spc29.38 \\
Trajectron++~\cite{salzmann2020trajectron++}   & ECCV   &2020 & 19.30\spc/\spc32.70 \\
PECNet~\cite{mangalam2020not} & ECCV &2020    & 9.96\spc/\spc15.88 \\
GroupNet~\cite{xu2022groupnet} & CVPR  &2022   & 9.31\spc/\spc16.11 \\
MemoNet~\cite{xu2022remember} & CVPR   &2022    & 8.56\spc/\spc12.66 \\
NPSN~\cite{bae2022non} & CVPR   &2022      & 8.56\spc/\spc11.85 \\
MID~\cite{gu2022stochastic} & CVPR  &2022    & 9.73\spc/\spc15.32 \\
LED~\cite{mao2023leapfrog} & CVPR  &2023      & 8.48\spc/\spc11.66 \\
TUTR~\cite{shi2023trajectory} & ICCV &2023      & 7.76\spc/\spc12.69 \\
EigenTrajectory~\cite{bae2023eigentrajectory} & ICCV  &2023    & 8.05\spc/\spc13.25 \\
MART~\cite{lee2024mart} & ECCV  &2024   & 7.43\spc/\spc11.82 \\
NMRF~\cite{fang2025neuralized} & ICLR &2025    & \underline{7.10}\spc/\spc \underline{11.11} \\
MoFlow~\cite{fu2025moflow} & CVPR  &2025     & 7.50\spc/\spc11.96 \\
MoFlow-IMLE~\cite{fu2025moflow} & CVPR  &2025     & 7.85\spc/\spc12.86 \\
\hline
\rowcolor{lightgray}
\textbf{Ours (\model)}
& --& --
& \textbf{7.03}\spc/\spc \textbf{11.07}
\\
\hline
\end{tabular}
\end{table}

\textbf{Evaluation on SDD.} We further evaluate \model\ on the SDD dataset~\cite{robicquet2016learning}, which contains diverse outdoor campus scenes. 
As reported in Table~\ref{tab:sdd}, \model\ achieves an ADE\spc/\spc FDE of \textbf{7.03}\spc/\spc\textbf{11.07} pixels, outperforming all competitive baselines, including NMRF (7.10\spc/\spc11.11) and MoFlow (7.50\spc/\spc11.96). 
Together with the ETH/UCY and NBA evaluations, this advantage underscores the applicability of \model\ across distinct trajectory-prediction settings.

\subsection{Ablation Studies}
\label{sec:ablation}
\begin{table*}[!t]
\centering
\caption{Ablation of the proposed components on ETH\spc/\spc UCY (minADE$_{20}$/minFDE$_{20}$ in meters, lower is better).  ``--'' indicates not applicable when signed utility is disabled. \textbf{Bold}: best; \underline{underline}: second best. }
\label{tab:full_ablation}
\footnotesize
\setlength{\tabcolsep}{4pt}
\renewcommand{\arraystretch}{1.2}
\begin{adjustbox}{max width=\textwidth}
\begin{tabular}{l|c|cccc|ccccc|c}
\hline
\multirow{2}{*}[-0.2ex]{\textbf{Variant}}
& \multirow{2}{*}[-0.2ex]{\textbf{CQC}}
& \multicolumn{4}{c|}{\textbf{Signed Utility}}
& \multicolumn{6}{c}{\textbf{Performance}} \\
\cline{3-12}
& & \textbf{EMA update}
& \textbf{Neg.}
& \textbf{Pos.}
& \textbf{Multi-H}
& \textbf{ETH}
& \textbf{HOTEL}
& \textbf{UNIV}
& \textbf{ZARA1}
& \textbf{ZARA2}
& \textbf{AVG} \\
\hline
\cnum{1} Base
& \xmark & -- & \xmark & \xmark & --
& 0.40\spc/\spc0.65
& \underline{0.12}\spc/\spc\underline{0.17}
& 0.25\spc/\spc0.41
& \underline{0.17}\spc/\spc\underline{0.30}
& \textbf{0.12}\spc/\spc\textbf{0.22}
& 0.21\spc/\spc0.35 \\
\hline

\cnum{2} w/o Signed Utility
& \cmark & -- & \xmark & \xmark & --
& 0.39\spc/\spc0.63
& \textbf{0.11}\spc/\spc\underline{0.17}
& \underline{0.23}\spc/\spc0.41
& \underline{0.17}\spc/\spc\underline{0.30}
& \textbf{0.12}\spc/\spc\textbf{0.22}
& \underline{0.20}\spc/\spc\underline{0.34} \\

\cnum{3} w/o CQC
& \xmark & \cmark & \cmark & \cmark & \cmark
& 0.38\spc/\spc0.62
& \textbf{0.11}\spc/\spc\underline{0.17}
& 0.24\spc/\spc0.41
& \underline{0.17}\spc/\spc0.31
& \textbf{0.12}\spc/\spc\textbf{0.22}
& 0.21\spc/\spc0.35 \\

\cnum{4} Frozen anchor
& \cmark & \xmark & \cmark & \cmark & \cmark
& 0.38\spc/\spc0.61
& \underline{0.12}\spc/\spc\underline{0.17}
& \underline{0.23}\spc/\spc\underline{0.40}
& \underline{0.17}\spc/\spc\underline{0.30}
& \underline{0.13}\spc/\spc\textbf{0.22}
& \underline{0.20}\spc/\spc\underline{0.34} \\

\cnum{5} w/o Negative
& \cmark & \cmark & \xmark & \cmark & \cmark
& 0.38\spc/\spc0.62
& \textbf{0.11}\spc/\spc\textbf{0.16}
& \underline{0.23}\spc/\spc\underline{0.40}
& 0.18\spc/\spc0.31
& \textbf{0.12}\spc/\spc\textbf{0.22}
& \underline{0.20}\spc/\spc\underline{0.34} \\

\cnum{6} w/o Positive
& \cmark & \cmark & \cmark & \xmark & \cmark
& 0.38\spc/\spc0.60
& \textbf{0.11}\spc/\spc\underline{0.17}
& \underline{0.23}\spc/\spc\underline{0.40}
& \underline{0.17}\spc/\spc\underline{0.30}
& \textbf{0.12}\spc/\spc\textbf{0.22}
& \underline{0.20}\spc/\spc\underline{0.34} \\

\cnum{7} Final-horizon only
& \cmark & \cmark & \cmark & \cmark & \xmark
& \underline{0.37}\spc/\spc\underline{0.58}
& \underline{0.12}\spc/\spc\underline{0.17}
& \underline{0.23}\spc/\spc\underline{0.40}
& \underline{0.17}\spc/\spc\underline{0.30}
& \underline{0.13}\spc/\spc\underline{0.23}
& \underline{0.20}\spc/\spc\underline{0.34} \\

\hline
\rowcolor{lightgray}
\cnum{8} \textbf{Ours (\model)}
& \cmark & \cmark & \cmark & \cmark & \cmark
& \textbf{0.36}\spc/\spc\textbf{0.55}
& \textbf{0.11}\spc/\spc\textbf{0.16}
& \textbf{0.22}\spc/\spc\textbf{0.39}
& \textbf{0.16}\spc/\spc\textbf{0.29}
& \textbf{0.12}\spc/\spc\textbf{0.22}
& \textbf{0.19}\spc/\spc\textbf{0.32} \\
\hline
\end{tabular}
\end{adjustbox}
\end{table*}

\begin{figure*}[!t] 
\centering 
\includegraphics[width=\textwidth]{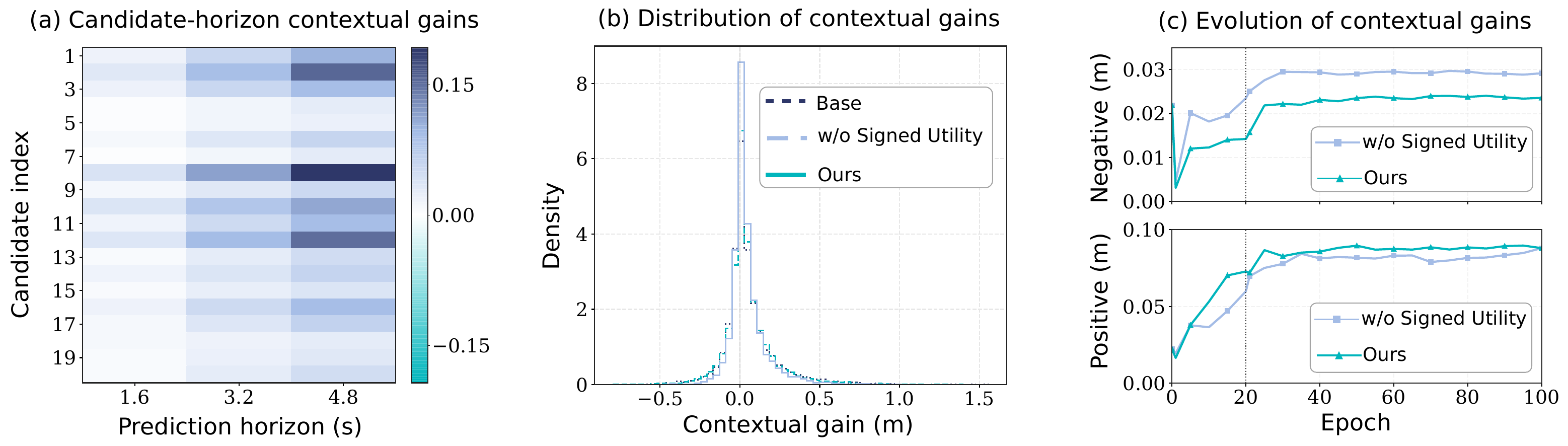} 
\caption{Contextual utility analysis.
(a) Candidate--horizon heatmap of contextual gains for \model, averaged over the fixed validation targets.
(b) Contextual-gain distributions for Base, w/o Signed Utility, and \model, where positive and negative values indicate beneficial and harmful contextual effects, respectively.
(c) Evolution of negative-gain magnitude (\textit{top}) and positive-gain magnitude (\textit{bottom}) during training for w/o Signed Utility and \model. 
The dotted vertical line marks the end of signed-utility supervision after epoch 20.}
\label{fig:signed_utility_analysis} 
\end{figure*}

\begin{figure*}[t] 
\centering 
\includegraphics[width=\textwidth]{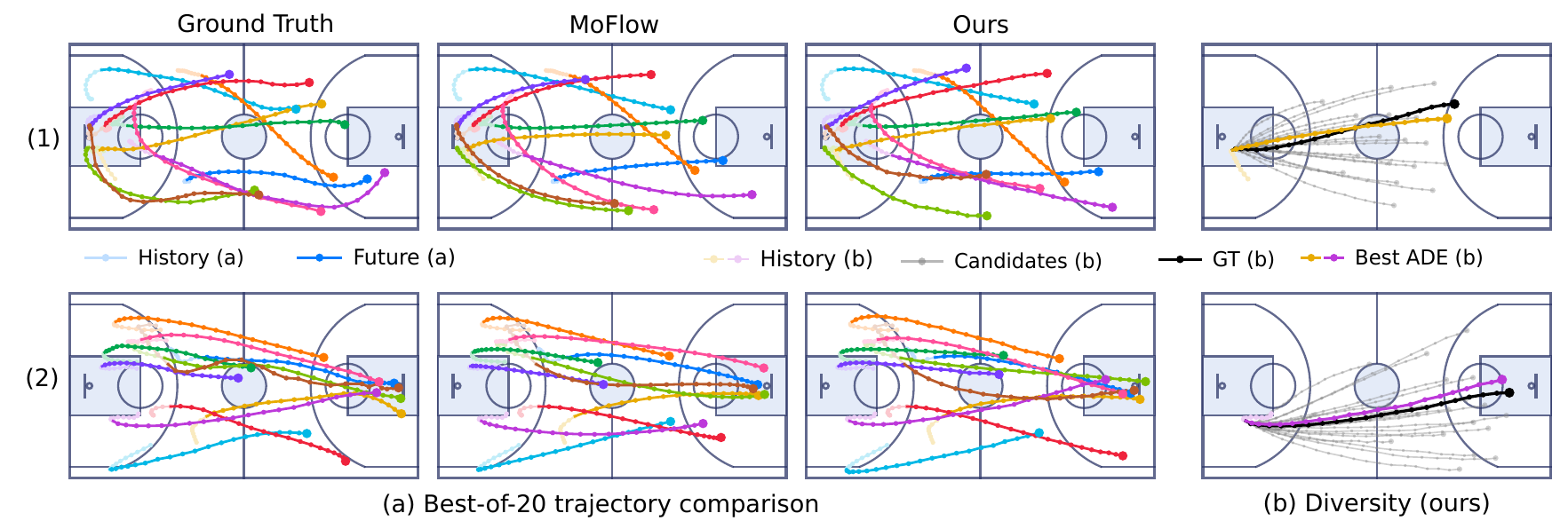} 
\caption{Qualitative results on the NBA dataset, with one scene per row. (a) Ground truth and best-of-20 predictions from MoFlow and \model, with the best ADE candidate selected independently for each agent and method. Lighter and darker shades denote observed and future trajectories, respectively, and agent colors are consistent across columns. 
(b) All 20 candidates (gray) generated by \model\ for one selected target per scene. Black denotes the ground truth, and the best ADE candidate uses the target's color in (a). Larger markers indicate the endpoints of future trajectories.}
\label{fig:nba_qualitative} 
\end{figure*}     

\begin{figure*}[t]
\centering
\begin{minipage}[t]{0.32\textwidth}
    \centering
    \includegraphics[width=\linewidth]{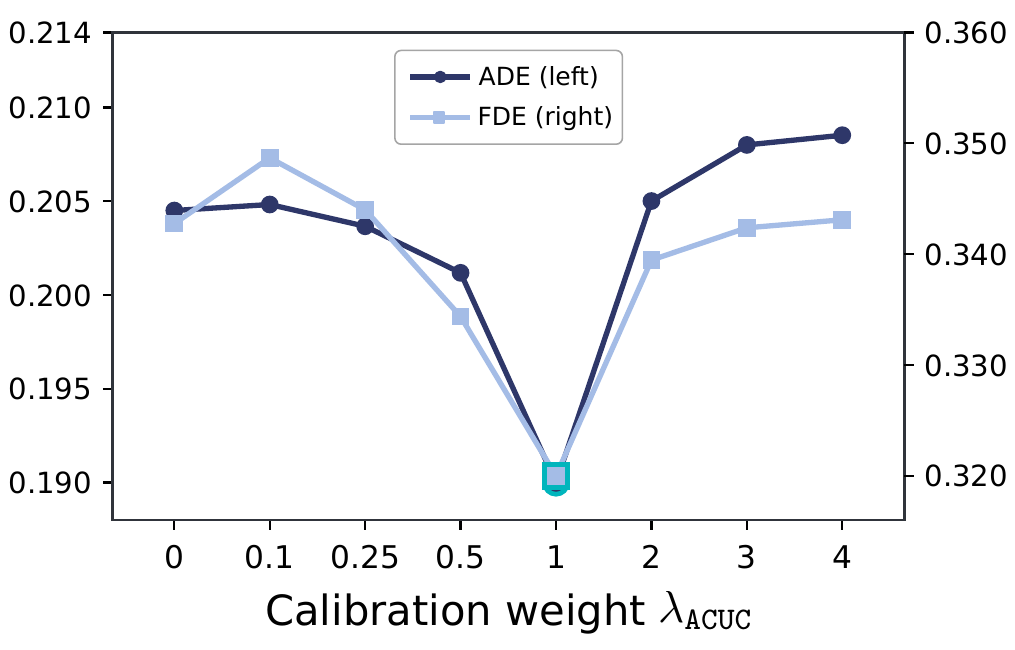}
    { (a) Effect of the calibration weight}
\end{minipage}\hfill
\begin{minipage}[t]{0.32\textwidth}
    \centering
    \includegraphics[width=\linewidth]{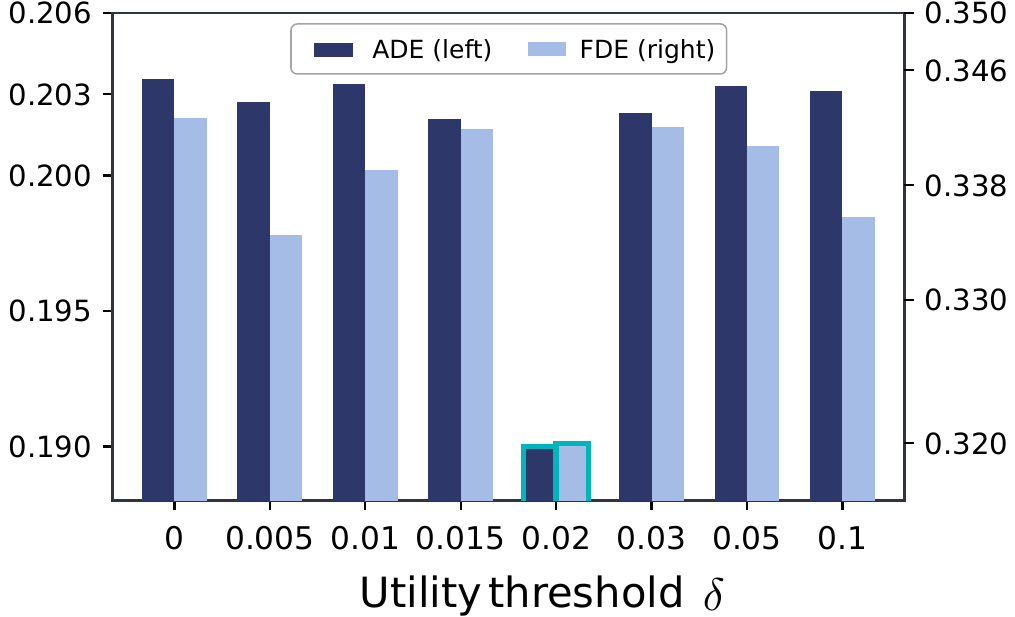}
    { (b) Effect of the utility threshold}
\end{minipage}\hfill
\begin{minipage}[t]{0.32\textwidth}
    \centering
    \includegraphics[width=\linewidth]{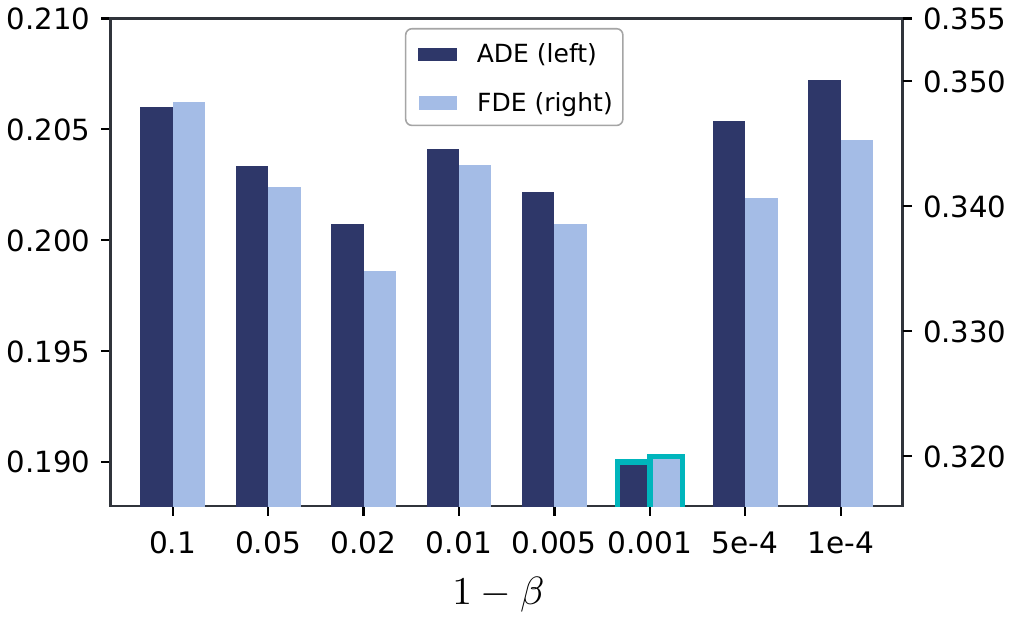}
    { (c) Effect of the EMA decay}
\end{minipage}
\caption{Parameter sensitivity of \model\ on ETH\spc/\spc UCY:
(a) calibration weight $\lambda_{\texttt{ACUC}}$,
(b) utility threshold $\delta$, and
(c) EMA anchor decay $\beta$.
Each parameter is varied independently while the others remain at their default settings.
The left and right axes report minADE$_{20}$ and minFDE$_{20}$ in meters, respectively, averaged over the five subsets. Cyan marks indicate the default settings ($\lambda_{\texttt{ACUC}}=1$, $\delta=0.02$, and $\beta=0.999$); in (c), the x-axis shows $1-\beta$.}
\label{fig:parameter_sensitivity}
\end{figure*}

\textbf{Component Contributions.}
Base disables CQC and signed utility calibration while retaining shared contextual features, decoder candidate queries, context dropout, and the base prediction objectives. In the Frozen anchor variant, EMA updates are disabled and the anchor remains at the predictor's random initialization.
In Table~\ref{tab:full_ablation}, \model\ achieves the best average performance (\textbf{0.19\spc/\spc0.32}\,m).
Removing signed utility yields 0.20\spc/\spc0.34\,m, whereas removing CQC yields 0.21\spc/\spc0.35\,m, matching Base at the reported precision. This suggests that signed utility provides limited average benefit without CQC in this setting. 
The benefit of the full model is particularly clear on ETH, where its final-step error (\textbf{0.55}\,m) is lower than those of the variants without signed utility (0.63\,m) and without CQC (0.62\,m).
Freezing the anchor, removing either signed-utility term, or restricting calibration to the final horizon yields an average error of 0.20\spc/\spc0.34\,m, with little change on ZARA2. Overall, these comparisons support combining CQC and signed utility with an updated anchor, both calibration terms, and multi-horizon calibration.

\textbf{Contextual Utility Analysis.}
To further analyze contextual utility, we randomly select 128 targets from the ETH leave-one-out validation split and keep them fixed across model variants and epochs.
For each model, we pair factual and counterfactual trajectories by initial noise and candidate index. At each evaluated horizon, contextual gain is the counterfactual ADE minus the factual ADE.
As shown in Fig.~\ref{fig:signed_utility_analysis}(a), the contextual gain of \model, averaged over the validation targets, varies across candidates and increases with the prediction horizon. 
Fig.~\ref{fig:signed_utility_analysis}(b) shows coexisting positive and negative gains for Base, w/o Signed Utility, and \model, whose potential cancellation in the mean motivates measuring their magnitudes separately.
Fig.~\ref{fig:signed_utility_analysis}(c) shows how the positive and negative contextual effects evolve during training.
The negative-gain (positive-gain) magnitude averages context-induced error increases (reductions) over all evaluated
targets, candidates, and horizons, assigning zero to entries without the corresponding effect.
Compared with w/o Signed Utility, \model\ shows lower negative-gain and higher positive-gain magnitudes over most evaluated epochs; at epoch 100, the former remains approximately 19.2\% lower, while the latter is comparable.
And we observe a similar pattern on NBA and SDD datasets. The training curves show that signed utility calibration reduces harmful contextual effects and strengthens beneficial ones over most of training.

\subsection{Qualitative Analysis}
To qualitatively examine \model\ in complex interactive scenarios, we visualize two NBA test scenes with long future trajectories. 
Fig.~\ref{fig:nba_qualitative}(a) compares the best-of-20 predictions from MoFlow and \model, with the minimum-ADE candidate selected independently for each agent and method. In these scenes, the predictions of \model\ lie closer to the ground-truth trajectories than those of MoFlow.
The difference is most visible for the selected target in each scene: \model\ shows smaller deviations along the future path.
Fig.~\ref{fig:nba_qualitative}(b) further shows all 20 candidates for these targets. 
The candidate set spans different motion directions and endpoint locations and includes trajectories that closely follow the ground truth.

\subsection{Parameter Sensitivity}
Finally, we investigate the effects of the framework's key parameters—the calibration weight $\lambda_{\texttt{ACUC}}$, the utility threshold $\delta$, and the EMA anchor decay $\beta$—on prediction performance on ETH/UCY. As shown in Fig.~\ref{fig:parameter_sensitivity}(a--c), the lowest average minADE$_{20}$/minFDE$_{20}$ values are approximately $0.190/0.320$\,m in all three panels, while the corresponding maxima in panels (a), (b), and (c) are $0.209/0.349$\,m, $0.204/0.343$\,m, and $0.207/0.348$\,m, respectively. Overall, both average errors vary within limited absolute ranges across the plotted parameter settings, with maximum variations of approximately $0.019$\,m and $0.029$\,m, respectively. 
Overall, prediction performance varies little within the tested ranges.

\section{Conclusion}
In this work, we present \model, an anchored contextual utility calibration framework for interaction-aware multi-agent trajectory prediction.
To isolate the effect of neighboring-agent context, \model\ keeps the target agent's motion history fixed and compares predictions with and without context at matched flow states and times. An EMA anchor then estimates contextual utility across prediction horizons by comparing its own prediction errors under the two conditions. These estimates guide a signed calibration objective that preserves beneficial gains, suppresses harmful responses, and applies no additional calibration penalty to neutral effects.
Experiments on ETH/UCY, NBA, and SDD show that \model\ achieves competitive prediction performance without additional calibration overhead at inference.

\bibliographystyle{IEEEtran} 
\bibliography{main}

\end{document}